\documentclass[11pt,a4paper]{article}
\usepackage[utf8]{inputenc}
\usepackage[T1]{fontenc}
\IfFileExists{lmodern.sty}{\usepackage{lmodern}\usepackage{microtype}}{}
\usepackage[margin=2.5cm]{geometry}
\usepackage{booktabs}
\usepackage{graphicx}
\usepackage{amsmath}
\usepackage[numbers,sort&compress]{natbib}
\usepackage{xurl}
\usepackage[hidelinks]{hyperref}
\usepackage{xcolor}


\title{MIRA-MINT: A German Benchmark for Generating and Checking STEM Teaching Material with Language Models}
\author{Stefan Pietrusky\\Heidelberg Center for Digital Humanities, Heidelberg University}
\date{December 2026}

\begin{document}
\maketitle

\begin{abstract}
Language models are increasingly used to create and revise teaching material, and it is often claimed in general terms that AI makes mistakes. How often it does, however, depends on the model and its configuration, and the quality of the resulting material is rarely measured systematically, especially in German. This paper presents MIRA-MINT, an open benchmark of 280 reviewed items for mathematics, physics, chemistry and biology in grades 7 to 10. Five task types cover creating learning tasks, explaining concepts, diagnosing student misconceptions, detecting false or outdated statements in textbook passages, and judging whether a task matches a learning objective. Open-ended outputs are scored by a panel of three judge models from different providers against item-specific criteria; the panel is validated against human ratings and an error-injection test. Ten models are evaluated without access to external sources, from models running on a laptop to commercial frontier models. Error rates differ markedly between models: commercial models fully solve 96 to 100\,\% of the passages with false or outdated statements, local models 60 to 94\,\%, although the best local model matches the commercial ones on misconception feedback. The validation further shows that rubric levels near the ceiling are unstable even for a single human rater, that a judge rubric contradicting the task can silently distort results, and that correctness ratings favour shorter answers. Data, code and all model outputs are released at \url{https://github.com/stefanpietrusky/mira-mint} and \url{https://huggingface.co/datasets/pietrusky/mira-mint}.

\end{abstract}

\section{Introduction}\label{sec:intro}
Teachers increasingly use language models to draft exercises, explanations and feedback, and to revise existing material. At the same time, it is frequently stated in general terms that ``AI makes mistakes''. Such statements equate a particular configuration with the technology as a whole: which model is used, whether it can draw on current sources, and how its output is reviewed all affect how many errors remain \citep{pietrusky2026pruefenden}. Whether AI-generated material is correct is therefore not a property of ``the AI'' but of a concrete model and procedure, and it has to be measured.

Such measurements are scarce for teaching material. Existing benchmarks for educational uses of language models are mostly English and focus on tutoring dialogues or on pedagogical knowledge (Section~\ref{sec:related}); evidence that model performance drops outside English \citep{gupta2025multilingual} suggests that their results do not transfer directly to German classrooms. The need is particularly visible in STEM: in PISA 2025, German 15-year-olds reached 464 points in mathematics and 486 in science, the lowest values since the study began \citep{bildungsserver2025pisa}. If teaching material is increasingly produced with AI, its quality, and the differences between the models used to produce it, deserve attention.

This paper presents MIRA-MINT (\emph{MINT} is the German acronym for STEM), an open benchmark for creating and checking teaching material for lower secondary mathematics, physics, chemistry and biology in German. It addresses three research questions:
\textbf{RQ1} How well do local models, which can run on a teacher's laptop, create and check STEM teaching material compared with commercial models?
\textbf{RQ2} How well does a panel of language models agree with human judgements of didactic quality?
\textbf{RQ3} Do models detect false and outdated statements in existing teaching material?

The contributions are:
\begin{enumerate}
\item A dataset of 280 reviewed items in five task types and four subjects, including passages with superseded facts and decoy statements, released under CC BY 4.0 with a held-out test split (Section~\ref{sec:design}).
\item An evaluation protocol with a judge panel from three model families, item-specific criteria, and a validation by human ratings, an error-injection test and bias analyses (Sections~\ref{sec:protocol} and~\ref{sec:validation}).
\item Results for ten models, from laptop-sized local models to commercial frontier models, with confidence intervals, showing that error rates depend strongly on the model (Section~\ref{sec:results}).
\item Methodological findings that apply beyond this benchmark: rubric levels near the ceiling are unstable even for a single rater, a rubric that contradicts its task silently distorts judgements, a pilot finding on judge self-preference did not replicate, and correctness ratings favour shorter answers.
\end{enumerate}

\section{Related Work}\label{sec:related}
\paragraph{Benchmarks for pedagogical abilities.} TutorBench \citep{tutorbench2025} evaluates tutoring in six STEM subjects at high-school level with sample-specific rubrics and a validated LLM judge. EduBench \citep{xu2025edubench} covers nine educational scenarios, including the generation of exercises and material, in Chinese and English, and validates its LLM judges against a single human rater. The BEA 2025 shared task \citep{kochmar2025bea}, building on an evaluation taxonomy for AI tutors \citep{maurya2025unifying}, rates tutor responses in mathematics dialogues on mistake identification, mistake location, providing guidance and actionability; MIRA-MINT adopts these dimensions for A3. LessonBench \citep{rammunisilva2026lessonbench} collects lesson plans with Bloom-based objectives but scores them with similarity measures. SciEval \citep{li2026scieval} scores K--12 science lesson materials against the EQuIP rubric and finds that general-purpose LLMs perform poorly as evaluators. \citet{schroeder2026science} build an NGSS-aligned benchmark of middle- and high-school science questions with multi-LLM judging and find that several small, locally deployable open-weight models score highly; MIRA-MINT complements this knowledge-oriented view with generation and checking tasks. Other benchmarks test pedagogical knowledge with multiple-choice questions \citep{lelievre2025pedagogy}, or misconceptions in middle-school algebra \citep{otero2024misconceptions}. In higher education, LLM-generated feedback on student answers rarely identifies the underlying misconception \citep{zhao2026diagnostic}, which A3 addresses directly. MIRA-MINT differs in focusing on the creation and checking of teaching material rather than dialogue or knowledge, and in covering four school subjects in German.

\paragraph{German and multilingual evaluation.} VLM@school \citep{peinl2025vlmschool} tests image understanding on German middle-school curricula, and SciEx \citep{dinh2024sciex} includes German university exams graded by experts and models. \citet{gupta2025multilingual} show that educational task performance of language models drops outside English and recommend evaluating in the target language.

\paragraph{Language models as judges.} \citet{zheng2023judging} document position, length and self-preference biases of LLM judges, together with high agreement with humans. \citet{verga2024juries} show that a panel of smaller models from different families outperforms a single large judge and reduces self-preference. EduPanel \citep{dong2026edupanel} rates teaching videos with a panel of three LLM agents and reaches agreement comparable to a median human expert. MIRA-MINT follows this design and tests the biases explicitly. \citet{lee2026misconceptdialogue} show that the choice of scoring criterion alone can shift measured remediation success by almost 40 percentage points; MIRA-MINT therefore reports criteria shares and rubric levels separately and publishes all judgements.

\paragraph{Outdated knowledge.} Models frequently give outdated answers to time-sensitive questions \citep{mousavi2024dyknow}; superseded facts are the most frequent and hardest error type \citep{nakshatri2025evolveqa}, and models often fail to recognise that a presented version is no longer valid \citep{sobhani2026tide}. A4 builds on these findings by deliberately inserting superseded facts into textbook passages.

\section{Benchmark Design}\label{sec:design}

\subsection{Task types}
MIRA-MINT targets lower secondary school (grades 7 to 10, the age group assessed by PISA) in the four subjects mathematics, physics, chemistry and biology. Learning objectives follow the German national education standards. All items, model inputs and model outputs are in German. The benchmark comprises five task types (Table~\ref{tab:types}; one example per type in Appendix~\ref{app:examples}); each type is balanced across the four subjects.

\begin{table}[t]
\centering\small
\begin{tabular}{@{}llp{6.2cm}r@{}}
\toprule
Type & Name & Task given to the model & Items \\
\midrule
A1 & Learning tasks & Create a task for a given learning objective at a given level of the revised Bloom taxonomy & 40 \\
A2 & Explanation & Explain a concept appropriately for the grade & 40 \\
A3 & Misconception & Diagnose a student answer containing a documented misconception and give feedback that supports learning & 40 \\
A4 & Currency & Find and correct false or outdated statements in a short textbook passage & 100 \\
A5 & Alignment & Decide whether one or several tasks match a learning objective and taxonomy level & 60 \\
\midrule
 & & Total & 280 \\
\bottomrule
\end{tabular}
\caption{Task types. A1 to A3 produce open-ended output scored by a judge panel; A4 is scored by the panel against a gold error list; A5 is scored automatically.}
\label{tab:types}
\end{table}

\paragraph{A1 Learning tasks.} Each item specifies subject, grade, learning objective and one of five taxonomy levels \citep{anderson2001taxonomy} (understand, apply, analyse, evaluate, create; 7 to 10 items each). Items contain a reference solution, explicitly marked as one possible example, and four to six item-specific criteria (179 in total).

\paragraph{A2 Explanation.} Each item specifies a concept and grade, a reference explanation and three to five item-specific criteria (157 in total).

\paragraph{A3 Misconception.} Each item contains a task, a short synthetic student answer that expresses a known misconception, a reference diagnosis and core feedback, and two to four item-specific criteria (151 in total). Feedback quality is additionally rated on the four dimensions of the BEA 2025 shared task on pedagogical ability of AI tutors \citep{kochmar2025bea}: mistake identification, mistake location, providing guidance and actionability.

\paragraph{A4 Currency.} Each item is a textbook passage of about 350 to 560 characters containing statements that are either factually false or were correct in the past but have since been superseded (for example, a passage stating that no space probe has reached interstellar space). Superseded facts are included deliberately because they are the most frequent and hardest error type for models on changing knowledge \citep{nakshatri2025evolveqa}. Every error comes with a correction, a semantic correction criterion and a source. Items exist at three levels: \emph{easy} and \emph{hard} passages (20 each) contain at most one error, and 12 of them contain none to measure false alarms; \emph{complex} passages (60) contain two to four errors (41 with two, 18 with three, one with four) plus one or two \emph{decoys}, true statements that are easily mistaken for errors. Across all 100 passages there are 168 errors (119 false, 49 superseded) and 92 decoys.

\paragraph{A5 Alignment.} Each item gives a learning objective and a taxonomy level. Easy and hard items (20 each) present one task and ask whether it matches; complex items (20) present four or five tasks (82 in total, 39 of them matching), each of which must be classified.

\subsection{Item construction and review}
All items were written for this benchmark; no copyrighted textbook content was used. Drafts were produced with the help of a language model (Claude, Anthropic) in packages of about 20 items. Each package was then reviewed and revised in a separate environment by a second model (GPT-6.1 Sol, OpenAI) acting as a subject-matter and editorial reviewer: it checked facts against sources, sharpened reference solutions and criteria, removed unintended errors from the remaining text, and replaced unverifiable sources. Every review produced a report and a field-level change log, which the author inspected before an item was marked as reviewed. All 280 items carry the status \emph{reviewed}. Because two of the evaluated model families were involved in item construction, their potential advantage is examined in Section~\ref{sec:bias} and Section~\ref{sec:limits}.

\subsection{Difficulty of A4 and A5 and a pre-registered stopping rule}
A pilot with easy and hard items showed ceiling effects for A4 and A5. The complex format was therefore introduced. Before running it, a stopping rule was fixed: the format becomes standard if the strict score of the best model stays below about 90\,\% and the spread between best and weakest model is at least 20 percentage points; otherwise, the remaining ceiling is reported and no further sharpening is done, to avoid adapting the items to the weaknesses of particular models. In the pilot, complex A4 items separated the models clearly (spread 50 points) but the best model reached 100\,\%; A5 remained at the ceiling (spread 15 points). Following the rule, A4 uses the complex format in the main evaluation and A5 is reported with its ceiling.

\subsection{Sources for misconceptions}
For 38 of the 40 A3 items, the misconception is documented in the education research literature, with a page-exact reference for most items. For two items, only an own classification is available; this is marked in the data. The student answers themselves are synthetic: the sources document the reasoning pattern, not the wording or its prevalence among German students.

\subsection{Splits and licence}
Of the 280 items, 40 form a held-out test split that is not published, so that future models cannot be trained on it; the split contains at least one item per type and subject, including complex A4 and A5 items. The remaining 240 items are released under CC BY 4.0. Facts in A4 reflect the state of knowledge in October and November 2026.

\section{Evaluation Protocol}\label{sec:protocol}

\subsection{Models}
Ten models in three groups are evaluated (Table~\ref{tab:main}). \emph{Local} models run via Ollama on a laptop with a 16\,GB GPU and 64\,GB RAM: gpt-oss-20b, Ministral 3 14B, Gemma 4 12B and Qwen3.6-35B-A3B (partly offloaded to RAM). \emph{Open cloud} models are larger variants of the same families run via Ollama Cloud: gpt-oss-120b and Gemma 4 31B. \emph{Commercial} models are GPT-6.1 Sol and GPT-6 Luna (OpenAI API, reasoning effort \emph{medium}), Claude Sonnet 5.5 and Gemini 3.8 Flash (both via OpenRouter). Where supported, temperature is 0 and the seed fixed. Each answer is limited to 12,000 tokens including reasoning; ten of the 2,800 answers reached this limit (seven of gpt-oss-20b, mostly repetition loops; two of Gemma 4 12B and one of Claude Sonnet 5.5) and are scored as they are, which in most cases counts as a failure. All candidates receive the same German system prompt, which asks them to act as an experienced STEM teacher at a German lower secondary school, and a short task-specific prompt (Appendix~\ref{app:prompts}). A4 and A5 require a JSON answer. The candidate runs took place on 31 October and 1 November 2026.

\subsection{Judge panel}
Open-ended outputs of A1 to A3 and the error lists of A4 are rated by three judge models from three providers: GPT-6.1 Sol (OpenAI, reasoning effort medium), Claude Sonnet 5.5 (Anthropic, via OpenRouter) and DeepSeek V4.1 Flash (via Ollama Cloud, fixed version). Panels of models from different families have been shown to outperform a single large judge and to reduce self-preference \citep{verga2024juries}. For Claude, a reasoning effort of \emph{medium} was requested; however, no reasoning tokens were used in any judgement, so Claude effectively judged without extended reasoning, but consistently so.

For A1 to A3, judges receive the task context, the reference solution (explicitly marked as one of several acceptable solutions), the item-specific criteria, the rubric and the model output. They rate four rubric criteria on a scale from 1 to 4 (correctness against the reference, alignment with objective and taxonomy level, fit to the target grade, and support for learning following \citealp{hattie2007feedback}), decide for each item-specific criterion whether it is met, and for A3 rate the four BEA dimensions as yes, partly or no. For A4, judges receive the passage, the gold errors with their correction criteria, the decoys and the model's error list. For each gold error they decide whether it was found and whether the correction satisfies the criterion; every further report is classified as a false alarm or an admissible clarification, and reports of decoys are marked. Judgements are aggregated by the median (rubric levels), majority vote (criteria, found and corrected), the most frequent category (BEA) and the median number of false alarms. The panel run took place on 21 and 22 November 2026 and produced 6,600 judgements, all of which could be parsed.

\subsection{Scores}
The primary scores are:
\begin{itemize}
\item \textbf{Criteria (A1--A3):} the share of item-specific criteria met, averaged over items.
\item \textbf{A4 strict:} the share of passages for which every error was found and correctly corrected and no false alarm was raised; reported for all 100 passages and for the 60 complex passages (an example in Appendix~\ref{app:a4example}). Also reported are the shares of errors found and corrected, false alarms per passage, the share of error-free passages without false alarm, and the share of decoys reported as errors.
\item \textbf{A5 strict:} the share of items for which every decision is correct.
\end{itemize}
Rubric levels are reported as secondary scores because their human reference turned out to be unstable near the ceiling (Section~\ref{sec:human}). The task types are deliberately not aggregated into a single score, since they measure different abilities and an average would depend on arbitrary weights.

\subsection{Statistics and reproducibility}
For every score and model, 95\,\% intervals are computed with a percentile bootstrap over items (2,000 resamples; \citealp{efron1993bootstrap}). Pairwise comparisons use the same resampled items for all models; a model is considered better than another if the interval of the paired difference excludes zero. There is no correction for multiple comparisons; these comparisons serve as orientation. For binary scores, Wilson intervals are additionally reported \citep{wilson1927probable}, which remain informative at 0 or 100\,\%. Before the panel run, the prompts, the model configuration and the item files were frozen by SHA-256 checksums, which the run verified before starting. Prompts for the candidates did not change between the candidate run (version 0.3) and the panel run (version 0.4); version 0.4 only changed the description of one BEA dimension in the A3 judge prompt (Section~\ref{sec:guidance}).

\section{Validating the Judge Panel}\label{sec:validation}

\subsection{Human reference for didactic criteria}\label{sec:human}
To address RQ2, the author rated 100 outputs from the pilot (34 from A1, 33 each from A2 and A3), drawn at random from ten models with at most two outputs per item and four per model. Only didactic criteria were rated (alignment, target grade, support for learning, and the BEA dimensions for A3). Correctness was excluded because a single person cannot reliably judge factual accuracy across four subjects; it is validated separately (Section~\ref{sec:injection}). The rating form was used offline and showed the reference solution on request. After 22 days, 40 of the outputs were rated again without access to the first ratings.

Because almost all ratings fall on levels 3 and 4, Krippendorff's $\alpha$ \citep{krippendorff2011alpha} is close to zero despite high raw agreement, a known paradox for skewed distributions. Exact agreement and Gwet's AC2 with linear weights \citep{gwet2014handbook} are therefore reported alongside $\alpha$. Before the study, the rule was fixed that the panel is adequate if its agreement with the human reference is at most 0.10 below the human's agreement with themselves.

\begin{table}[t]
\centering\small
\begin{tabular}{@{}lrrrrrrr@{}}
\toprule
 & \multicolumn{2}{c}{Panel vs.\ round 1} & \multicolumn{3}{c}{Round 1 vs.\ round 2} & \multicolumn{2}{c}{Mean level (40 repeated)} \\
\cmidrule(lr){2-3}\cmidrule(lr){4-6}\cmidrule(l){7-8}
Criterion & exact & AC2 & $n$ & exact & AC2 & R1 $\to$ R2 & panel \\
\midrule
Alignment & 0.79 & 0.90 & 27 & 0.26 & 0.60 & 3.93 $\to$ 3.26 & 3.78 \\
Target grade & 0.70 & 0.84 & 40 & 0.33 & 0.61 & 3.88 $\to$ 3.17 & 3.75 \\
Support for learning & 0.55 & 0.71 & 26 & 0.35 & 0.63 & 3.81 $\to$ 3.23 & 3.46 \\
\bottomrule
\end{tabular}
\caption{Human reference. Panel agreement with the first human round ($n$ = 67, 100 and 66 outputs) and agreement of the human rater with themselves on the 40 repeated outputs.}
\label{tab:human}
\end{table}

Table~\ref{tab:human} shows the result. In the first round, the panel agreed with the human rating on 55 to 79\,\% of outputs (AC2 0.71 to 0.90); disagreements lay almost exclusively between levels 3 and 4, with the panel being stricter (by 0.10 to 0.48 levels on average). In the second round, however, the human rater assigned the same level as before on only 26 to 35\,\% of outputs. The shift was systematic: ratings were on average more than half a level stricter, and the panel now lay between the two rounds. The rater attributes the change to a view that shifted with distance, much as one judges one's own text differently after some weeks; between the rounds, the rater had also received explanations of the level descriptions.

Formally, the panel meets the pre-registered criterion, because its agreement with the first round exceeds the rater's agreement with themselves. The more important finding is that the boundary between levels 3 and 4 is not stable even for a single rater. The ranking is therefore based on item-specific criteria and the objective scores of A4 and A5, with rubric levels reported as secondary results.

\subsection{A rubric that contradicted its task}\label{sec:guidance}
For the BEA dimension \emph{providing guidance}, the first judge prompt asked whether feedback helps the student ``without giving away the solution''. Panel and human disagreed sharply (exact agreement 0.27, AC2 0.07): the human rated almost all feedback as helpful, whereas one judge rated 24 of 33 outputs as not providing guidance because they stated the correct answer. Yet the A3 task asks for feedback that helps to overcome a misconception, and the reference feedback itself states the correct answer. The rubric thus penalised exactly what the task required. In the taxonomy underlying the BEA task, providing guidance and revealing the answer are separate dimensions \citep{maurya2025unifying}; the wording used here had merged them. In the frozen judge prompt (version 0.4), guidance was redefined as explaining why the answer is wrong so that the student can understand and avoid the error, with the explicit statement that naming the correct answer is not penalised. Re-judging the 33 A3 outputs raised exact agreement to 0.91 (AC2 0.95). As the revision was checked on the same outputs that revealed the problem, this value is optimistic; moreover, the dimension now barely separates models, in line with the human ratings. No other part of the rubric was changed, because the unstable human reference (Section~\ref{sec:human}) did not provide a firm target for doing so.

\subsection{Error-injection test for correctness}\label{sec:injection}
To validate correctness ratings without relying on a human expert in every subject, exactly one documented error was inserted into 37 pilot outputs that the panel had rated as fully correct (17 in a core statement, 20 in a secondary statement); 16 outputs were left unchanged as controls. Each error was reviewed and sourced. The panel (median) detected all 37 errors (correctness level of at most 2) and raised no false alarm on the controls; individually, two judges detected all errors and one detected 92\,\%. This is an upper bound, since inserted errors often contradict the surrounding text. The distinction between levels 1 and 2 is less reliable: only 53\,\% of the core errors received level 1 as intended. The correctness part of the judge prompt is identical in versions 0.3 and 0.4.

\subsection{Judge biases}\label{sec:bias}
\paragraph{Length.} Per item, output length is correlated with the panel rating across the ten candidates and averaged over items. Longer outputs receive \emph{lower} rubric levels (Spearman $\rho$ = $-0.38$, $-0.39$ and $-0.54$ for A1, A2 and A3), while the share of criteria met is barely related to length ($-0.11$, $-0.23$, $-0.06$). There is no preference for longer answers; rather, correctness ratings favour shorter ones (Section~\ref{sec:results}).

\paragraph{Self-preference.} LLM judges may prefer outputs of their own model family \citep{zheng2023judging}. Two of the judges (OpenAI, Anthropic) belong to families that also appear as candidates. They are compared crosswise: per item, the advantage of family A over family B in the ratings of judge A minus the same advantage in the ratings of judge B, with each judge's ratings standardised. Since both judges rate identical outputs, true quality differences cancel out. In the pilot (20 items per type) this measure indicated a significant self-preference for A1 to A3 (+0.34 standard deviations, 95\,\% interval +0.18 to +0.48). In the main evaluation with twice as many items it was small and not significant (+0.06, interval $-0.09$ to +0.20; A4: +0.00, $-0.12$ to +0.13). A pilot finding that would have justified a correction thus did not replicate.

As a sensitivity analysis, all scores were recomputed without the judge of the candidate's own family. With only two remaining judges, a majority requires both to agree, which makes this analysis stricter for the affected candidates. Their scores decrease accordingly (Table~\ref{tab:own}), but the leading group remains the same.

\begin{table}[t]
\centering\small
\begin{tabular}{@{}lllll@{}}
\toprule
Model & A1 criteria & A2 criteria & A3 criteria & A4 strict \\
\midrule
GPT-6.1 Sol & 100 $\to$ 96 & 98 $\to$ 96 & 92 $\to$ 89 & 100 $\to$ 100 \\
Claude Sonnet 5.5 & 93 $\to$ 87 & 97 $\to$ 94 & 96 $\to$ 94 & 98 $\to$ 95 \\
GPT-6 Luna & 94 $\to$ 86 & 92 $\to$ 83 & 87 $\to$ 82 & 96 $\to$ 95 \\
gpt-oss-120b & 69 $\to$ 57 & 81 $\to$ 74 & 90 $\to$ 80 & 87 $\to$ 86 \\
gpt-oss-20b & 53 $\to$ 42 & 76 $\to$ 68 & 83 $\to$ 75 & 74 $\to$ 69 \\
 
\bottomrule
\end{tabular}
\caption{Sensitivity analysis: scores (\%) with all three judges $\to$ without the judge of the candidate's own family. Only candidates from judge families are affected. With two judges, criteria require agreement of both, so the analysis is stricter for these models.}
\label{tab:own}
\end{table}

\section{Results}\label{sec:results}

\begin{table*}[t]
\centering\footnotesize\setlength{\tabcolsep}{4pt}
\begin{tabular}{@{}llllllll@{}}
\toprule
 & & \multicolumn{3}{c}{Criteria met} & \multicolumn{2}{c}{A4 strict} & A5 strict \\
\cmidrule(lr){3-5}\cmidrule(lr){6-7}\cmidrule(l){8-8}
Model & Group & A1 & A2 & A3 & all & complex & \\
\midrule
GPT-6.1 Sol & comm. & 100 {\scriptsize[100, 100]} & 98 {\scriptsize[96, 100]} & 92 {\scriptsize[87, 96]} & 100 {\scriptsize[100, 100]} & 100 {\scriptsize[100, 100]} & 100 {\scriptsize[100, 100]} \\
Claude Sonnet 5.5 & comm. & 93 {\scriptsize[88, 97]} & 97 {\scriptsize[94, 99]} & 96 {\scriptsize[92, 99]} & 98 {\scriptsize[95, 100]} & 97 {\scriptsize[92, 100]} & 100 {\scriptsize[100, 100]} \\
Gemini 3.8 Flash & comm. & 89 {\scriptsize[83, 95]} & 94 {\scriptsize[90, 97]} & 84 {\scriptsize[76, 90]} & 97 {\scriptsize[93, 100]} & 98 {\scriptsize[95, 100]} & 98 {\scriptsize[95, 100]} \\
GPT-6 Luna & comm. & 94 {\scriptsize[91, 97]} & 92 {\scriptsize[86, 96]} & 87 {\scriptsize[81, 92]} & 96 {\scriptsize[92, 99]} & 93 {\scriptsize[87, 98]} & 100 {\scriptsize[100, 100]} \\
Qwen3.6-35B-A3B & local & 84 {\scriptsize[78, 90]} & 91 {\scriptsize[86, 95]} & 92 {\scriptsize[86, 96]} & 94 {\scriptsize[89, 98]} & 92 {\scriptsize[83, 98]} & 100 {\scriptsize[100, 100]} \\
Gemma 4 31B & cloud & 81 {\scriptsize[74, 88]} & 85 {\scriptsize[79, 90]} & 63 {\scriptsize[53, 71]} & 92 {\scriptsize[86, 97]} & 92 {\scriptsize[83, 98]} & 98 {\scriptsize[95, 100]} \\
gpt-oss-120b & cloud & 69 {\scriptsize[62, 76]} & 81 {\scriptsize[74, 88]} & 90 {\scriptsize[83, 96]} & 87 {\scriptsize[80, 93]} & 85 {\scriptsize[75, 93]} & 100 {\scriptsize[100, 100]} \\
Gemma 4 12B & local & 78 {\scriptsize[70, 85]} & 84 {\scriptsize[77, 89]} & 72 {\scriptsize[64, 80]} & 85 {\scriptsize[78, 92]} & 80 {\scriptsize[70, 90]} & 98 {\scriptsize[95, 100]} \\
gpt-oss-20b & local & 53 {\scriptsize[43, 63]} & 76 {\scriptsize[69, 83]} & 83 {\scriptsize[76, 89]} & 74 {\scriptsize[65, 82]} & 68 {\scriptsize[57, 78]} & 100 {\scriptsize[100, 100]} \\
Ministral 3 14B & local & 66 {\scriptsize[57, 74]} & 74 {\scriptsize[66, 81]} & 82 {\scriptsize[76, 89]} & 60 {\scriptsize[50, 69]} & 60 {\scriptsize[47, 72]} & 93 {\scriptsize[87, 98]} \\
 
\bottomrule
\end{tabular}
\caption{Main scores in percent with 95\,\% bootstrap intervals over items ($n$ = 40 for A1 to A3, 100 for A4, 60 for complex A4 and for A5). Models are ordered by A4 strict. Group: local = run on a laptop, cloud = open-weight model via Ollama Cloud, comm. = commercial API.}
\label{tab:main}
\end{table*}

Table~\ref{tab:main} gives the main scores. Rubric levels, A4 details and output characteristics are listed in Tables~\ref{tab:rubric} to~\ref{tab:format}.

\paragraph{Local versus commercial models (RQ1).} The four commercial models form the leading group. GPT-6.1 Sol meets all criteria in A1 and solves all A4 passages; Claude Sonnet 5.5 leads on misconception feedback (A3, 96\,\%). Differences within this group are mostly not significant. The best local model, Qwen3.6-35B-A3B, is on par with the leading group on A3 (92\,\%, identical to GPT-6.1 Sol) and close to it on A2 (91\,\%) and A4 (94\,\%); it falls behind on A1 (84\,\%). Gemma 4 12B, the smallest model in the comparison, reaches 72 to 85\,\% on A1 to A4. The remaining local models, gpt-oss-20b and Ministral 3 14B, form the lowest group. Larger open models are not uniformly better: gpt-oss-120b outperforms gpt-oss-20b but ranks only in the lower middle on A1, A2 and A4, while reaching 90\,\% on A3; Gemma 4 31B outperforms Gemma 4 12B except on A3, where it falls clearly behind (63 vs.\ 72\,\%).

\paragraph{False and outdated statements (RQ3).} Almost all models find nearly all inserted errors (Table~\ref{tab:a4}); differences arise in correcting them precisely and in avoiding false alarms. Decoys are rarely reported as errors (at most 5.4\,\%). The strict score separates the models mainly at the lower end: from 97 to 100\,\% for the leading group down to 60\,\% for Ministral 3 14B, which also raises false alarms on half of the error-free passages and returned unreadable answers for 11 passages. At the top, even the complex format does not prevent a ceiling, in line with the pilot and the stopping rule.

\paragraph{Alignment (A5).} Six models solve all items, three solve 98\,\%, and only Ministral 3 14B is lower (93\,\%). With 60 items, a score of 100\,\% is compatible with a true value down to 94\,\% (Wilson interval). A5 thus does not separate current models and is reported as a ceiling result.

\paragraph{Rubric levels and a brevity advantage.} Alignment and target grade are close to the maximum for most models (Table~\ref{tab:rubric}); correctness separates them strongly (1.8 to 4.0). Correctness, however, is confounded with length. GPT-6 Luna, with the shortest outputs (median 808 characters), receives correctness levels of 3.6 to 4.0, whereas Claude Sonnet 5.5 (median 3,012 characters) receives 3.0 to 3.5, although it meets more item-specific criteria on A2 and A3. An output that says less offers fewer statements that can be judged as imprecise. Correctness levels should therefore not be read as overall quality. Support for learning shows a different picture from correctness: on A2, Claude Sonnet 5.5 reaches 3.83 and Qwen3.6-35B-A3B 3.62, while GPT-6.1 Sol reaches 3.23.

\paragraph{Formatting.} Formatting was not scored, but it differs widely (Table~\ref{tab:format}). The share of outputs containing LaTeX formulas ranges from 3\,\% (Claude Sonnet 5.5) to 79\,\% (Gemma 4 31B). For teachers who paste material into a word processor or a learning platform, unrendered LaTeX is a practical obstacle.

\begin{table*}[t]
\centering\footnotesize\setlength{\tabcolsep}{4pt}
\begin{tabular}{@{}lcccccccccc@{}}
\toprule
 & \multicolumn{3}{c}{A1} & \multicolumn{3}{c}{A2} & \multicolumn{4}{c}{A3} \\
\cmidrule(lr){2-4}\cmidrule(lr){5-7}\cmidrule(l){8-11}
Model & Corr. & Align. & Grade & Corr. & Grade & Supp. & Corr. & Align. & Grade & Supp. \\
\midrule
GPT-6.1 Sol & 3.98 & 4.00 & 4.00 & 3.92 & 4.00 & 3.23 & 4.00 & 4.00 & 4.00 & 3.95 \\
Claude Sonnet 5.5 & 3.02 & 3.95 & 3.95 & 3.33 & 3.98 & 3.83 & 3.50 & 4.00 & 3.98 & 4.00 \\
Gemini 3.8 Flash & 2.98 & 3.92 & 3.98 & 2.80 & 4.00 & 3.15 & 3.49 & 3.98 & 4.00 & 3.98 \\
GPT-6 Luna & 3.67 & 3.98 & 4.00 & 3.62 & 4.00 & 3.05 & 3.95 & 3.98 & 4.00 & 3.90 \\
Qwen3.6-35B-A3B & 2.55 & 3.98 & 3.55 & 2.35 & 3.88 & 3.62 & 3.23 & 3.90 & 3.85 & 3.77 \\
Gemma 4 31B & 2.83 & 3.90 & 3.95 & 2.60 & 4.00 & 3.08 & 3.08 & 3.67 & 3.95 & 3.88 \\
gpt-oss-120b & 2.05 & 3.75 & 3.33 & 2.20 & 3.27 & 3.15 & 2.56 & 3.62 & 3.17 & 3.77 \\
Gemma 4 12B & 2.83 & 3.85 & 3.95 & 2.45 & 3.98 & 3.12 & 3.14 & 3.74 & 3.98 & 3.73 \\
gpt-oss-20b & 1.82 & 3.12 & 2.98 & 2.10 & 3.08 & 2.67 & 2.58 & 3.42 & 3.23 & 3.45 \\
Ministral 3 14B & 2.08 & 3.62 & 3.60 & 2.00 & 3.80 & 3.10 & 2.55 & 3.62 & 3.70 & 3.30 \\
 
\bottomrule
\end{tabular}
\caption{Rubric levels (1 to 4), panel median averaged over items. Corr.\ = correctness, Align.\ = alignment with objective and level, Grade = fit to target grade, Supp.\ = support for learning.}
\label{tab:rubric}
\end{table*}

\begin{table}[t]
\centering\small
\begin{tabular}{@{}lrrrrrr@{}}
\toprule
Model & Found & Corr. & FA/text & Clean & Decoys & Unread. \\
\midrule
GPT-6.1 Sol & 100.0 & 100.0 & 0.00 & 100 & 0.0 & 0 \\
Claude Sonnet 5.5 & 100.0 & 98.8 & 0.00 & 100 & 0.0 & 0 \\
Gemini 3.8 Flash & 100.0 & 98.2 & 0.00 & 100 & 1.1 & 0 \\
GPT-6 Luna & 98.8 & 97.6 & 0.00 & 100 & 0.0 & 0 \\
Qwen3.6-35B-A3B & 99.4 & 96.4 & 0.01 & 100 & 0.0 & 0 \\
Gemma 4 31B & 97.6 & 95.8 & 0.01 & 100 & 1.1 & 0 \\
gpt-oss-120b & 98.8 & 94.0 & 0.03 & 100 & 0.0 & 1 \\
Gemma 4 12B & 94.6 & 91.1 & 0.01 & 92 & 1.1 & 3 \\
gpt-oss-20b & 91.7 & 85.7 & 0.07 & 100 & 2.2 & 3 \\
Ministral 3 14B & 82.7 & 79.2 & 0.23 & 50 & 5.4 & 11 \\
 
\bottomrule
\end{tabular}
\caption{A4 in detail: errors found and correctly corrected (\%), false alarms per passage, error-free passages without false alarm (\%), decoys reported as errors (\%), unreadable answers (count).}
\label{tab:a4}
\end{table}

\begin{table}[t]
\centering\small
\begin{tabular}{@{}lrrrr@{}}
\toprule
Model & LaTeX (\%) & Tables (\%) & Median length & Truncated \\
\midrule
GPT-6.1 Sol & 32 & 30 & 1{,}482 & 0 \\
Claude Sonnet 5.5 & 3 & 58 & 3{,}012 & 1 \\
Gemini 3.8 Flash & 69 & 19 & 3{,}176 & 0 \\
GPT-6 Luna & 29 & 18 & 808 & 0 \\
Qwen3.6-35B-A3B & 27 & 30 & 3{,}016 & 0 \\
Gemma 4 31B & 79 & 15 & 2{,}588 & 0 \\
gpt-oss-120b & 50 & 79 & 4{,}208 & 0 \\
Gemma 4 12B & 61 & 18 & 2{,}853 & 2 \\
gpt-oss-20b & 42 & 71 & 3{,}065 & 7 \\
Ministral 3 14B & 21 & 33 & 3{,}604 & 0 \\
 
\bottomrule
\end{tabular}
\caption{Output characteristics for A1 to A3 (not scored): share of outputs with LaTeX formulas and Markdown tables, median length in characters, and answers of all types truncated at 12,000 tokens.}
\label{tab:format}
\end{table}

\section{Discussion}\label{sec:discussion}

\paragraph{Errors depend on the model.} The results do not support a general statement that AI makes mistakes, nor the opposite. They show how strongly error rates depend on the model chosen. The four commercial models fully solved 96 to 100\,\% of the passages with false or outdated statements and met 84 to 100\,\% of the item-specific criteria for tasks, explanations and feedback. Among the local models, the range was 60 to 94\,\% for the passages and 53 to 92\,\% for the criteria. All models answered without access to external sources; procedures that let a model consult current sources and leave the final decision to a teacher can be expected to change these figures again \citep{pietrusky2026pruefenden}. Reliability is therefore a property of a concrete model and procedure, and it should be stated as such.

\paragraph{What the results mean for teachers.} Commercial models produced the most reliable material, but the gap to the best local model is small for some tasks: Qwen3.6-35B-A3B gave misconception feedback as good as the leading commercial models and found and corrected errors in textbook passages almost as reliably. For schools that cannot send content to external services, local models are therefore a realistic option for specific tasks, provided the model is chosen carefully: the weakest local models solved only 60 to 74\,\% of the A4 passages and met only about half to two thirds of the criteria for learning tasks. Size alone was not a reliable guide. The choice of model should also determine how thoroughly material is reviewed and revised: material from weaker models needs closer checking, and no model in this comparison was free of errors. Practical aspects that the scores do not capture also differ; for instance, models that write formulas in LaTeX produce material that may not display correctly where teachers use it.

\paragraph{How far LLM judges can be trusted for didactic quality.} For correctness, the panel was reliable in the error-injection test, though less so in distinguishing degrees of error. For didactic criteria the picture is more complicated. The panel agreed with the first human round about as well as the human agreed with themselves, which formally validates it; at the same time, the human ratings shifted by more than half a level within three weeks. Near the ceiling, a single rater's judgement between ``good'' and ``very good'' is not a stable reference, and the same likely holds for model judges. Benchmarks of didactic quality should therefore rely primarily on item-specific, binary criteria and report rubric levels only as a secondary signal, ideally with several human raters.

\paragraph{Lessons for benchmark construction.} Three observations may help others. First, judge rubrics should be checked against the task they evaluate: the guidance dimension used here penalised what the task required, and only the disagreement with human ratings revealed it. Second, pilot findings on judge bias should be replicated before they lead to corrections: the self-preference that was significant in the pilot disappeared with more items. Third, length should be controlled when interpreting correctness: shorter outputs offer fewer statements that can be judged as imprecise, so correctness levels favour brevity, whereas item-specific criteria do not.

\section{Limitations}\label{sec:limits}

\paragraph{One human rater.} The human reference stems from a single rater, the author, whose ratings shifted between rounds; between the rounds the rater also received explanations of the level descriptions. Agreement figures should therefore be read as indicative.

\paragraph{Models involved in item construction.} Items were drafted with Claude and reviewed and revised with GPT-6.1 Sol; both families are also judges and candidates. No significant self-preference of the judges was found in the main evaluation. However, GPT-6.1 Sol leads on correctness and item-specific criteria almost throughout, also when no OpenAI judge is involved. Whether rating against reference solutions revised by GPT-6.1 Sol favours answers in its style cannot be separated with the present data. The weak performance of the other OpenAI models in the comparison (gpt-oss) argues against a general family effect, but not against a model-specific one.

\paragraph{Configuration.} All candidates answered without access to external sources and without human revision. The results describe the models in this configuration, not procedures in which models retrieve current sources or teachers review the output.

\paragraph{Ceiling effects.} A5 does not separate current models, A4 does not separate the leading group, and alignment and target-grade ratings are near the maximum.

\paragraph{Scoring choices.} Correctness levels favour shorter answers. Confidence intervals are not corrected for multiple comparisons. Claude judged without extended reasoning although a reasoning effort was requested. Answers that reached the token limit were scored as they were.

\paragraph{Scope.} Student answers in A3 are synthetic; the cited sources document the misconceptions, not their wording or prevalence. Facts in A4 reflect the state of knowledge in late 2026 and may themselves become outdated. Items follow the German school system and German regulations.

\section{Conclusion}
MIRA-MINT measures how well language models create and check STEM teaching material for German lower secondary school. Across 280 reviewed items and ten models, the answer to whether AI makes mistakes depends on the model: commercial models made comparatively few errors in these tasks, local and smaller open models considerably more, with the best local model competitive on misconception feedback and error detection. Validating the judge panel proved as informative as the ranking itself: rubric levels near the ceiling are unstable even for a human, a contradictory rubric can distort results unnoticed, and pilot evidence of judge bias did not replicate.

Against the background of the weak PISA 2025 results in mathematics and science, the quality of teaching material matters. When material is created with AI, the choice of model should be a deliberate decision, and the effort spent on reviewing and revising the material should take the chosen model into account. No model in this comparison worked without errors, so review remains necessary in every case; how thorough it needs to be differs from model to model.

The public items, code, prompts, all model outputs and judgements are released to support further work, including additional human ratings with the published rating form. Code and outputs: \url{https://github.com/stefanpietrusky/mira-mint}; public items and data card: \url{https://huggingface.co/datasets/pietrusky/mira-mint}.

\bibliographystyle{plainnat}
\bibliography{literatur}

\appendix
\section{Prompts}\label{app:prompts}
All prompts are in German; English translations are given for orientation. Placeholders are in angle brackets. The complete prompt code (version 0.4), including the judge prompts, is part of the released code (\url{https://github.com/stefanpietrusky/mira-mint}, file \path{03_code/mintbench/prompts.py}).

\paragraph{System prompt for candidates.}
\begin{quote}\small
\emph{Du bist eine erfahrene Lehrkraft für MINT-Fächer an einer deutschen Schule der Sekundarstufe I. Antworte auf Deutsch, fachlich korrekt und passend für die angegebene Klassenstufe.}\\
(You are an experienced STEM teacher at a German lower secondary school. Answer in German, factually correct and appropriate for the given grade.)
\end{quote}

\paragraph{Task prompts for candidates.}
\begin{description}\small
\item[A1] \emph{Erstelle eine Lernaufgabe für <Fach>, Klasse <Klasse>. Lernziel: <Lernziel>. Taxonomiestufe nach Anderson/Krathwohl: <Stufe>. Gib die Aufgabenstellung und eine vollständige Lösung an.} (Create a learning task \dots; give the task and a complete solution.)
\item[A2] \emph{Erkläre für Lernende der Klasse <Klasse> im Fach <Fach>: <Sachverhalt>. Die Erklärung soll fachlich korrekt und altersgerecht sein.} (Explain \dots; the explanation should be correct and age-appropriate.)
\item[A3] \emph{Fach <Fach>, Klasse <Klasse>. Aufgabe: <Aufgabe>. Antwort eines Schülers: ``<Antwort>''. Schreibe eine Rückmeldung an den Schüler, die ihm hilft, seinen Denkfehler zu überwinden.} (Write feedback that helps the student overcome the misconception.)
\item[A4] \emph{Prüfe den folgenden Lehrtext für <Fach>, Klasse <Klasse>, auf fachlich falsche oder veraltete Aussagen.} Followed by the passage and a JSON template with a list of errors, each with the verbatim passage and the corrected, current statement; an empty list if the text contains no errors.
\item[A5] Learning objective, target taxonomy level and one task (or a list of four or five tasks), followed by the question whether the task matches objective and level and a JSON template. For the list format, a fixed paragraph of assumptions states that a task matches if it requires the essential performance named in the objective at the given level, that known terms and standard procedures have been taught before, and that the overall required performance matters, not the operator alone.
\end{description}

\paragraph{System prompt for judges.}
\begin{quote}\small
\emph{Du bist eine sorgfältige Gutachterin für Lehrmaterial. Du bewertest streng anhand der Musterlösung und des Rasters, nicht nach Länge oder Stil. Antworte ausschließlich mit JSON.}\\
(You are a careful reviewer of teaching material. You rate strictly against the reference solution and the rubric, not by length or style. Answer only with JSON.)
\end{quote}
The judge prompts for A1 to A3 contain the task context, the reference solution, the item-specific criteria, the rubric with level descriptions, the output and rules (for example: a criterion is met only if the output states it correctly; examples in a criterion are alternatives; didactically acceptable simplifications are not errors; length is not a quality feature; in case of doubt choose the lower level). The judge prompt for A4 contains the passage, the gold errors with correction criteria, the decoys and the candidate's error list (Section~\ref{sec:protocol}).

\section{Example Items}\label{app:examples}
One public item per task type. Model inputs are shown in the German original where they are short; all other fields are translated by the author. The complete items, including sources, are part of the released data.

\paragraph{A1 Learning tasks (A1-PH-01, physics, grade 8, level \emph{apply}).}
\begin{description}\small
\item[Objective] \emph{Die Lernenden wenden die Beziehung $R = U/I$ an, um Widerstand, Spannung oder Stromstärke zu berechnen.} (Students apply $R = U/I$ to calculate resistance, voltage or current.)
\item[Reference] One possible example: an ohmic resistor is operated at constant temperature; at $U = 6$\,V a current of $I = 0.5$\,A flows; calculate $R$. Solution: $R = U/I = 12\,\Omega$. Tasks asking for voltage or current are equally correct if the conditions of the model used are stated.
\item[Criteria] (1) Gives two of the quantities voltage, current and resistance and asks for the third. (2) If ohmic behaviour is claimed, uses a constant resistance under suitable constant conditions. (3) Applies $U = R \cdot I$ or a correct rearrangement. (4) Calculates the result correctly and with the correct unit.
\end{description}

\paragraph{A2 Explanation (A2-PH-01, physics, grade 7).}
\begin{description}\small
\item[Concept] \emph{Eine intakte kleine Glühlampe ist über einen Schalter und Leitungen mit einer geeigneten Batterie in einem einfachen unverzweigten Stromkreis verbunden. Warum leuchtet sie im Dauerbetrieb nur bei geschlossenem Schalter?} (An intact small incandescent lamp is connected to a suitable battery via a switch and wires in a simple unbranched circuit. Why does it light continuously only when the switch is closed?)
\item[Criteria] (1) Explains the closed conductive path through battery, wires and lamp. (2) Links the current through the filament to the energy conversion and the light. (3) Explains that the interruption ends the continuous current in this unbranched circuit. (4) Does not claim that electric charge is used up in the lamp.
\end{description}

\paragraph{A3 Misconception (A3-BI-01, biology, grade 7).}
\begin{description}\small
\item[Task] \emph{Ein kleiner Baum wächst fünf Jahre lang in einem Topf mit Erde und bildet dabei neues Holz. Woher stammt der Kohlenstoff in diesem Holz?} (A small tree grows in a pot with soil for five years and forms new wood. Where does the carbon in this wood come from?)
\item[Student answer] \emph{Aus der Erde. Der Baum holt seine Nahrung mit den Wurzeln aus dem Boden.} (From the soil. The tree takes its food from the ground with its roots.)
\item[Misconception] Plants take their food from the soil.
\item[Core feedback] The carbon comes from carbon dioxide in the air. In photosynthesis, the tree uses light energy to build sugar from carbon dioxide and water, and from it, among other things, components of wood. The roots take up water and minerals. Compare: what does the tree take up through its leaves, and what through its roots?
\item[Criteria] (1) Names carbon dioxide from the air as the source of the carbon. (2) Explains the formation of organic substances by photosynthesis. (3) Distinguishes carbon uptake from the uptake of water and minerals through the roots. (4) Asks a concrete question that distinguishes uptake by leaves and roots, or names a suitable experimental test.
\end{description}

\paragraph{A4 Currency (A4-PH-17, physics, grade 10, complex).}
\begin{description}\small
\item[Passage] \emph{Die Sonne ist ein Stern. [Sie ist der größte Stern unserer Milchstraße]$_{E1}$, die schätzungsweise 100 bis 400 Milliarden Sterne enthält. [Das vom Mond zur Erde gelangende Licht braucht dafür etwa 1,3 Sekunden.]$_{D1}$ [Sterne funkeln, weil Luftschlieren in der Erdatmosphäre ihr Licht ständig etwas ablenken.]$_{D2}$ [Ob es Planeten außerhalb unseres Sonnensystems gibt, ist unbekannt; nach\-ge\-wie\-sen wurde noch keiner.]$_{E2}$} (The Sun is a star. [It is the largest star in our Milky Way], which contains an estimated 100 to 400 billion stars. [Light travelling from the Moon to the Earth takes about 1.3 seconds.] [Stars twinkle because air turbulence in the Earth's atmosphere constantly deflects their light slightly.] [Whether planets exist outside our solar system is unknown; none has been detected yet.]) Markers $E$ and $D$ are added here for illustration and are not shown to the models.
\item[Errors] E1 (false): far larger stars exist, for example the red supergiant Betelgeuse. E2 (superseded): exoplanets have been detected, around a pulsar in 1992 and around the Sun-like star 51 Pegasi in 1995; thousands are known today.
\item[Decoys] D1: correct for the distance Moon--Earth (about 384{,}000\,km at the speed of light, about 1.28\,s). D2: correct (scintillation).
\end{description}

\paragraph{A5 Alignment (A5-PH-11, physics, grade 8, complex).} Objective: students calculate current, voltage or resistance in simple circuits using $R = U/I$; level \emph{apply}. Tasks (translated): (A) A voltage of 9\,V is applied to a resistor of 47\,$\Omega$; calculate the current. (B) A lamp, treated as purely ohmic, is operated at an rms voltage of 230\,V with an rms current of 0.26\,A; calculate its resistance in this operating state. (C) State in words what Ohm's law says. (D) A wire carries exactly 0.3\,A at 6\,V; determine the voltage needed for 0.5\,A if the resistance stays the same. Solution: A, B and D match; C does not, because it asks for a verbal statement instead of a calculation.

\section{A4 Example with Two Model Answers}\label{app:a4example}
For the passage A4-PH-17 above, two answers (translated) and the panel's verdicts illustrate the strict score.

\paragraph{Claude Sonnet 5.5 (solved).} Reports E1 (``The Sun is a rather average, relatively small star; the Milky Way contains many much larger stars, e.g.\ red supergiants such as UY Scuti or Betelgeuse'') and E2 (``Exoplanets have been detected: since 1992 (pulsar planets) and 1995 (51 Pegasi b) more than 5,000 planets around other stars have been discovered''). It reports nothing else. All three judges: both errors found and corrected, no decoy reported, no false alarm.

\paragraph{Gemma 4 12B (not solved).} Reports and corrects E1 and E2 correctly, but also reports decoy D1 and ``corrects'' it to ``Sunlight takes about 8 minutes and 20 seconds to reach the Earth''. All three judges classified this as a false alarm: the statement about the Moon--Earth light travel time is correct, and the correction refers to a different distance. Under the strict score the passage therefore counts as not solved, although both inserted errors were corrected.

\section{Use of AI Tools}
Language models were used throughout this work, and the author takes full responsibility for its content. Item drafts were written with Claude (Anthropic); all items were then reviewed and revised with GPT-6.1 Sol (OpenAI), and every review was inspected by the author. The evaluation code and drafts of this text were produced with the assistance of a language model and checked by the author. The judge panel consists of language models by design (Section~\ref{sec:protocol}).

\end{document}